\pdfoutput=1

\documentclass[10pt,twocolumn,letterpaper]{article}

\usepackage[pagenumbers]{paperstyle}
\usepackage{color}

\usepackage{cuted}      %
\usepackage{currfile}
\usepackage{caption}
\usepackage{graphicx}
\usepackage{booktabs}
\usepackage{multirow}
\usepackage{colortbl}
\usepackage{amsmath,amssymb}
\usepackage{amsthm}
\newtheorem{proposition}{Proposition}

\definecolor{linkblue}{rgb}{0.21,0.49,0.74}
\usepackage[pagebackref,breaklinks,colorlinks,allcolors=linkblue]{hyperref}

\newcommand{\projectpage}{https://yangchenchen-jin.github.io/SGE-page/}

\newcommand{\papertitle}{Scaling Gain Estimator: Learning to Allocate Test-Time Compute Dynamically\\for Vision-Language-Action Models}
\title{\vspace*{-16pt}\papertitle\vspace{-12pt}}

\author{
Yangchenchen Jin\textsuperscript{1} \quad
Yuning Han\textsuperscript{1} \quad
Yudong Liu\textsuperscript{2} \quad
Yunze Man\textsuperscript{3} \\
Lin Duan\textsuperscript{2} \quad
Tamer Kahveci\textsuperscript{1} \quad
Hongxu Yin\textsuperscript{3}\thanks{Work done during time at NVIDIA.} \quad
Jingwei Sun\textsuperscript{1} \\
\textsuperscript{1}University of Florida \quad
\textsuperscript{2}Duke University \quad
\textsuperscript{3}NVIDIA
}

\begin{document}
\maketitle
\enlargethispage{18.5pt}
\begin{abstract}

Test-time scaling (TTS) improves the performance of vision-language-action (VLA) models by sampling multiple candidate actions and selecting the best one at each action step. However, applying TTS at every step introduces substantial computational overhead from both candidate generation and selection, significantly increasing task completion time. We observe that the effectiveness of TTS varies substantially between action steps, and applying TTS at certain steps can even reduce task success rates. Motivated by this observation, we propose the Scaling Gain Estimator (SGE), which learns ``when to scale'' by predicting the expected improvement in task success from applying TTS at the current step. SGE is a lightweight linear model built on the frozen VLA policy's representations. It is trained using only binary success/failure feedback from TTS rollouts, requiring neither expert demonstrations nor state resets. By selectively allocating additional computation only to steps where TTS is predicted to be beneficial, SGE improves both task success rates and execution efficiency over full-time TTS. We evaluate SGE in both simulation and real-world environments over multiple VLA policies and TTS strategies.  
Code and demo videos are available on our project page: \url{\projectpage}.

\end{abstract}

\section{Introduction}
\label{sec:intro}

Vision-language-action (VLA) models \cite{brohan2023rt,kim2024openvla,black2024pi_0,bjorck2025gr00t} , pre-trained on large-scale robotic datasets, have achieved remarkable performance and strong generalization capabilities in robotic manipulation tasks. 
Test-time scaling (TTS), the best-of-$N$ recipe that powers language models \cite{cobbe2021training,brown2024large}, has also been applied on VLA to improve the performance.
TTS on VLA is achieved by sampling multiple candidate action chunks from the policy and let a selector choose the one to execute at each decision step. There are several published TTS strategies: 
CoVer \cite{kwok2026scaling}, which selects among the sampled action candidates with a contrastive verifier; RoboMonkey \cite{kwok2025robomonkey}, which ranks them with a learned reward model; and TACO \cite{yang2025steering}, which picks the candidate with the highest pseudo-count of familiarity.
With $\pi_0$ \cite{black2024pi_0} on SIMPLER \cite{li2024evaluating},
running CoVer at every step raises the success rate from $40\%$ to $59\%$.

\begin{figure*}[t]
\centering
\includegraphics[width=\textwidth]{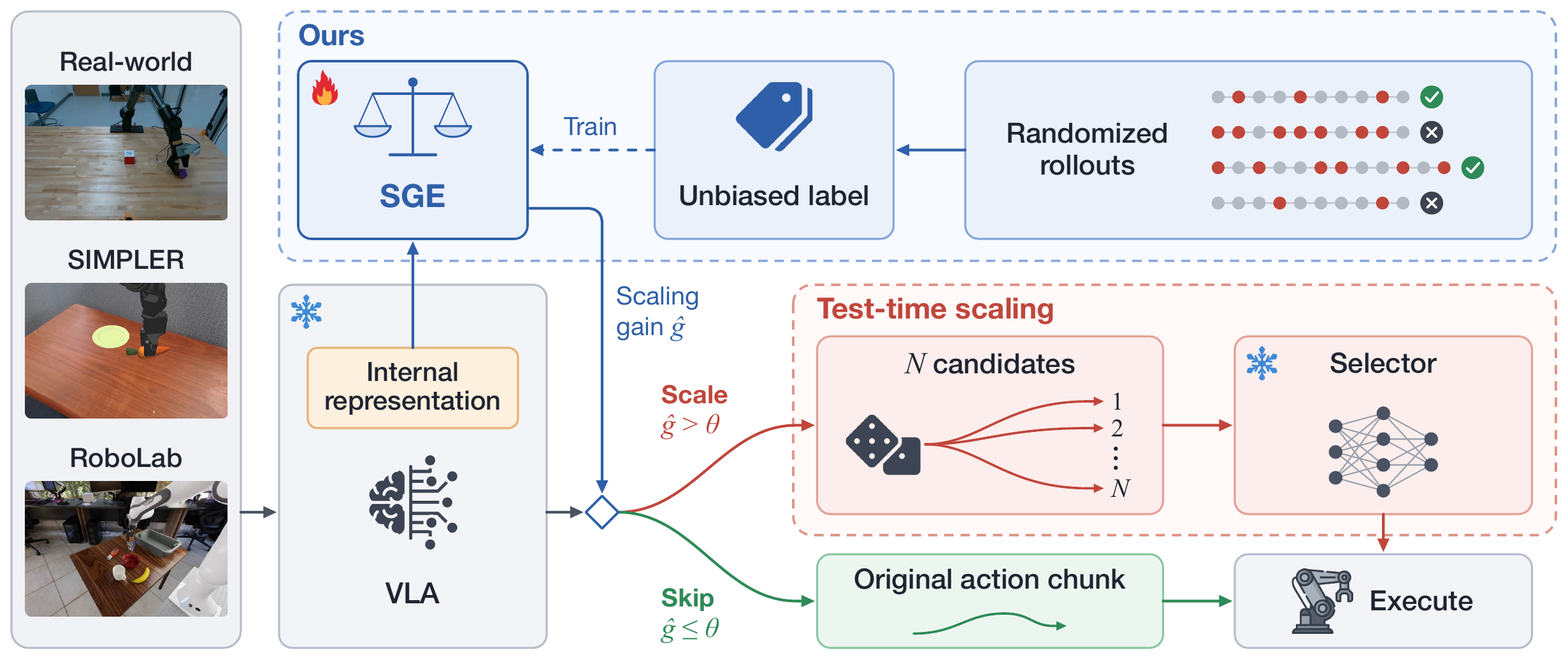}
\caption{\textbf{The SGE decides \emph{when} to scale, before any candidate exists.} At each decision step, the
SGE reads the internal representation that the frozen VLA has already computed and predicts the scaling gain
$\hat g$. If $\hat g>\theta$, the TTS is triggered at this step: samples $N$ candidates and picks the one to execute. Otherwise the step is skipped: the original action chunk is executed and the selector is never called. The decision costs one dot product ($10^{-5}$\,s) and no candidate. The SGE
is trained offline with unbiased labels built from randomized rollouts. Snowflake: frozen model; flame: trained model.}
\label{fig:pipeline}
\end{figure*}

However, the existing methods apply TTS and call the selectors at every decision step, which is not a good schedule.
On the one hand, applying TTS at every step introduces substantial computational overhead from both candidate generation and selection, significantly increasing task completion time.
For instance, applying original TTS strategy on $\pi_0$ where each step samples $40$ candidates and calls the RoboMonkey, a $7$B reward model on all of them, the calls take more than half of the episode's wall-clock time, and the execution time for an episode increase $3.4$ times on NVIDIA B200 GPU.
On the other hand, we observe that the effectiveness of TTS varies substantially between steps. 
We discover that the benefit of applying TTS concentrates in a few steps. Partially scaling a random half of the steps is able to nearly match the performance of scaling all of the steps in some cases (\cref{tab:main}), while applying TTS at certain steps can even reduce the success rate of the task.

Motivated by these observations, we propose \emph{Scaling Gain Estimator} (SGE), a plug-in module of VLA models that learns ``when to scale'' by predicting the scaling gain --- the expected improvement in task success from applying TTS on the current step.
It is a lightweight linear model on the frozen VLA policy's representation of the current step, shown in \cref{fig:pipeline}. 
The action candidates are sampled, and the selector is called only where TTS is predicted to be beneficial, i.e., the predicted gain score is positive or above a designed threshold.

It is challenging to design a training method and the label to make the scaling gain effect learnable for SGE. 
Whether a step deserved extra compute is a causal problem that can't be observed directly. 
The outcome of a task arrives once at the end of the episode, making it hard to justify which exact steps contribute to its success or failure. 
One intuitive way to measure the scaling gain is to branch rollouts from a saved mid-episode state, and calculate the success rate with and without TTS starting from this state.
However, this method needs state resets for both robot arms and object layout, which is hard to achieve in real-world evaluation. 
We instead design a training method based on ordinary rollouts from the start of the task in which every decision step is scaled at random with a given probability.
Based on these ordinary rollouts, we construct an unbiased estimate of the scaling gain of each step as the label for training. The signals needed for constructing labels are just each step's decision on whether to trigger TTS, and the episode's binary success/failure feedback.

With $\pi_0$ \cite{black2024pi_0} and GR00T~N1.7 \cite{bjorck2025gr00t} on the SIMPLER benchmark \cite{li2024evaluating} and three published TTS strategies, the SGE conducts TTS on only $30$--$40\%$ of the steps and can exceed the success rate of scaling every step by up to $5.8$ points in some task, while cutting the inference time per episode by $16$--$40\%$.
With $\pi_{0.5}$ \cite{intelligence2025pi_} on the RoboLab benchmark \cite{yang2026robolab} it scales less than half of the steps and exceeds original TTS strategy by $2.7$--$19.4$ points with all three selectors, with $46$--$49\%$ less inference time per episode.
In a real-world evaluation, it raises the success rate $4$--$6$ points above that of scaling every step, with $44$--$52\%$ of the TTS calls and $19$--$30\%$ shorter task completion time.

In summary, our contributions are as follows:
\begin{enumerate}\itemsep0pt
\item We discovered the effectiveness of test-time scaling varies substantially between the steps of an episode for VLA policies,
and scaling some steps can reduce the success rate. 
Thus scaling every step is not optimal. 
\item We present the Scaling Gain Estimator (SGE), a lightweight linear model on the policy's own representation that
learns ``when to scale'' by predicting the gain of scaling a step.  %

\item We show that across three VLA policies, three published TTS strategies, two simulation benchmarks and a real-world evaluation,
allocating computations only to steps SGE predicts to be beneficial consistently exceeds the success rate of full test-time scaling and other baselines, with substantially less compute and time per episode. 
\end{enumerate}

\section{Related Work}
\label{sec:related}

\paragraph{Test-time scaling for VLAs.}
Sampling multiple actions and selecting one with a verifier has become a common way to improve the performance of VLA policies
\cite{brohan2023rt,kim2024openvla,black2024pi_0,bjorck2025gr00t}. 
CoVer trains contrastive verifiers on
image, instruction and action \cite{kwok2026scaling}, 
RoboMonkey scores perturbed action samples with a vision-language
reward model \cite{kwok2025robomonkey}, 
TACO keeps the executed action close to the demonstration manifold with a
pseudo-count on the policy's features \cite{yang2025steering}, 
and a learned value function steers generalist policies
such as Octo \cite{nakamoto2024steering,team2024octo}. 
The recipe itself comes from language models
\cite{cobbe2021training,wang2022self,lightman2024let,brown2024large}. 
However, all of these methods apply TTS at every step, introducing substantial computational overhead that reduces the effectiveness of model inference. 

\paragraph{Allocating compute adaptively.}
Spending computation where it helps has a long history, from adaptive computation time and early exit in neural networks \cite{graves2016adaptive,teerapittayanon2016branchynet,schuster2022confident,raposo2024mixture} 
to the allocation
of test-time compute in language models by the predicted difficulty of a query
\cite{snell2025scaling,damani2025learning,manvi2024adaptive}. 
However, our goal is to allocate test time compute across the steps of a closed-loop episode,
whose outcome is observed once at the end. 
Thus, the causal gain of scaling can't be obtained directly following the methods calculating the difficulty of the input.

\paragraph{Uncertainty-triggered scaling in robotics.}
VLA-ATTC \cite{li2026vla} scales a step when two sampled action chunks disagree. 
However, this methods needs to sample at least two candidates at each step, as well as the difference between candidates can't tell us whether TTS is needed for the current step.
We implement its trigger (ATTC-style, \cref{sec:supp_attc}) as a baseline in our experiments to show that it is not working in all the scenarios.
\section{Method}
\label{sec:method}

\subsection{Problem Setup: When to Scale}
An episode $i$ consists of decision steps $t=1,\dots,T_i$; at each one the policy is queried and an action chunk
\cite{zhao2023learning} is executed. A TTS system either executes the policy's default chunk or takes the expensive
path: sample $N$ candidate chunks, score them with a selector $\mathcal S$ and execute the best. Let $a_{i,t}\in\{0,1\}$
denote this choice and $y\in\{0,1\}$ the success of the episode; $e$ is the \emph{trigger rate}
(the original TTS strategy is $e=1$, the policy alone $e=0$), and a \emph{schedule} decides $a_{i,t}$ from what is known at step $t$.
Existing methods fix $a_{i,t} = 1$ 
and improve $\mathcal S$; we keep $\mathcal S$ fixed and learn the schedule.

\subsection{The Scaling Gain Estimator (SGE)}
\label{sec:sge}

\paragraph{Definition of scaling gain.}
For an episode $i$ and decision step $t$, let $y^{(1)}_{i,t}$ and $y^{(0)}_{i,t}$ denote the outcome the episode would reach if the step
were scaled or skipped, the later steps being randomly scaled with the same probability $e_i$. 
The \emph{scaling gain} of a representation $h_{i,t}$ in trajectory $i$ at the $t$-th step is the expected
causal effect of this decision on task's success:
\begin{equation}
g^\star(h_{i,t})=\mathbb{E}\bigl[\,y^{(1)}_{i,t}-y^{(0)}_{i,t}\mid h_{i,t}\,\bigr],
\label{eq:gstar}
\end{equation}
that is, the success rate of such steps when scaled minus their success rate when skipped.

\paragraph{The scaling gain estimator.}
The SGE predicts the scaling gain --- the expected improvement in task success from applying TTS on the current step. Its input is the token average $h_{i,t}$ of the representation the action head is conditioned on (the VLM prefix of $\pi_0$, the backbone features of GR00T N1.7; $2{,}048$-dimensional for all our policies), which exists
before the action candidate does. To guarantee the inference and adaptation efficiency, the estimator is a linear model learned from ridge regression \cite{hoerl1970ridge},
$\hat g(h_{i,t})=w^\top h_{i,t}+b$, on the labels of \cref{sec:label}. 
It can fit in
closed form in minutes on a CPU. 
At test time the step is scaled if and only if
\begin{equation}
\hat g(h_{i,t})>\theta, \qquad \theta \ge 0 .
\label{eq:rule}
\end{equation}
where a positive $\hat g(h_{i,t})$ indicates that conducting TTS will be beneficial at this step.
We choose $\theta=0$ as a default threshold for our SGE.

\subsection{Training Data and Label Construction}
\label{sec:label}

\paragraph{Challenge.}
Whether a step deserves extra compute is a causal question that can't be observed directly. 
The outcome of a task arrives once at the end of the episode, making it hard to judge which exact steps contribute to its success or failure. 
The trivial way to measure the scaling gain is to branch rollouts from a saved mid-episode state, and calculate the mean success rate starting from this state.
However, this method needs state resets for both robot arms and object layout, which is hard to achieve in real-world evaluation. 

\begin{figure}[t]\centering
\includegraphics[width=\linewidth]{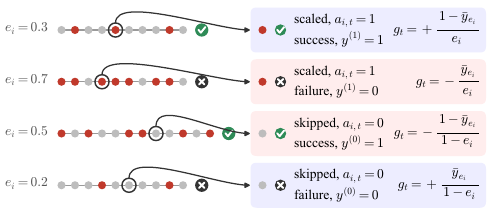}
\caption{\textbf{Randomized rollouts and labels.} Left: four
training rollouts, one dot per decision step from the start of the task, each step TTS is triggered (red) with the rollout's
designed probability $e_i$ or skipped (grey), until success (check) or failure (cross). Right: the four forms of the
label $g_{i,t}$ of \cref{eq:gain} by decision and outcome, 
each pointed to by
a ringed step; $\bar y_{e_i}$: mean success of the trigger rate $e_i$.}
\label{fig:collect}
\end{figure}

\paragraph{Training Data Collection.}
We design a training method based on ordinary rollouts from the start of the task. %
Each rollout scales each of its steps randomly and independently with a given probability $e$, held fixed within the rollout and varied across rollouts (\cref{sec:experiments}).
The signals needed for training are just each step's decision on whether to trigger TTS, and the episode's binary success/failure feedback. %
The rollouts need neither expert demonstrations nor state resets on a real robot. 
The layouts for collecting the training data are disjoint from the evaluation layouts.
We collect the data with nine trigger rate 
$e = [0.1,\dots,0.9]$
for each evaluation settings. 
We denote the total number of episodes we collect for each setting as $n$, and the number of steps for an episode $i$ as $T_i$, where $i \in [n]$. 
The trigger rate for episode $i$ is denoted as $e_i$.

\paragraph{Label.}
Each step of our randomized rollouts is labeled as
\begin{equation}
g_{i,t}=\bigl(y^{(a_{i,t})}_{i,t}-\bar y_{e_i}\bigr)\left(\frac{a_{i,t}}{e_i}-\frac{1-a_{i,t}}{1-e_i}\right),
\label{eq:gain}
\end{equation}
where $\bar y_{e}$ is the mean success of the rollouts run with the TTS trigger rate $e$. 
The \emph{sign} of the label says whether scaling the current step brings benefits or not. 
Its \emph{magnitude} measures how large this step's contribution is to the outcome.
We theoretically show that this label is actually an unbiased estimate of the scaling gain of a step.

\paragraph{From labels to the gain.}
We have the definition of scaling gain in \cref{eq:gstar} and the label design in \cref{eq:gain}.
\begin{proposition}[Unbiased label]\label{prop:unbiased}
If (i) $a_{i,t} \sim \mathrm{Bernoulli}(e_i)$, with the rollout's known
$e_i \in (0,1)$, is drawn independently of
$\big(h_{i,t},\, y^{(0)}_{i,t},\, y^{(1)}_{i,t}\big)$, and
(ii) $\bar{y}_{e_i}$ is a fixed number for each trigger rate $e_i$,
then the label of Eq.~\eqref{eq:gain} is an unbiased estimate of the
scaling gain:
$\mathbb{E}\big[\, g_{i,t} \mid h_{i,t} \,\big] = g^{\star}(h_{i,t})$.
\end{proposition}
\noindent 
Both conditions hold in our data and label construction: the decision is random and independent draw, and $\bar y_{e_i}$ is computed
once for each $e_i$; nothing is assumed about the policy, the selector or the environment (proof in
\cref{sec:supp_theory}). 
The SGE
is thus a linear estimate of $g^\star(h_{i,t})$,
and our default setting $\theta=0$ scales the steps where this estimate is positive.

\paragraph{Training loss.}
The SGE is fit to the labels of all decision steps of the training rollouts by ridge regression
\cite{hoerl1970ridge}:
\begin{equation}
\min_{w,\,b}\;\frac{1}{M}\sum_{i\in [n]}\sum_{t\in [T_i]}\bigl(w^\top h_{i,t}+b-g_{i,t}\bigr)^2+\lambda\,\lVert w\rVert_2^2 ,
\label{eq:loss}
\end{equation}
where $M=\sum_{i=1}^{n}T_i$ and $\lambda$ is the regularization weight. %
\section{Experiments}
\label{sec:experiments}

\begin{figure*}[t]\centering
\includegraphics[width=0.95\textwidth]{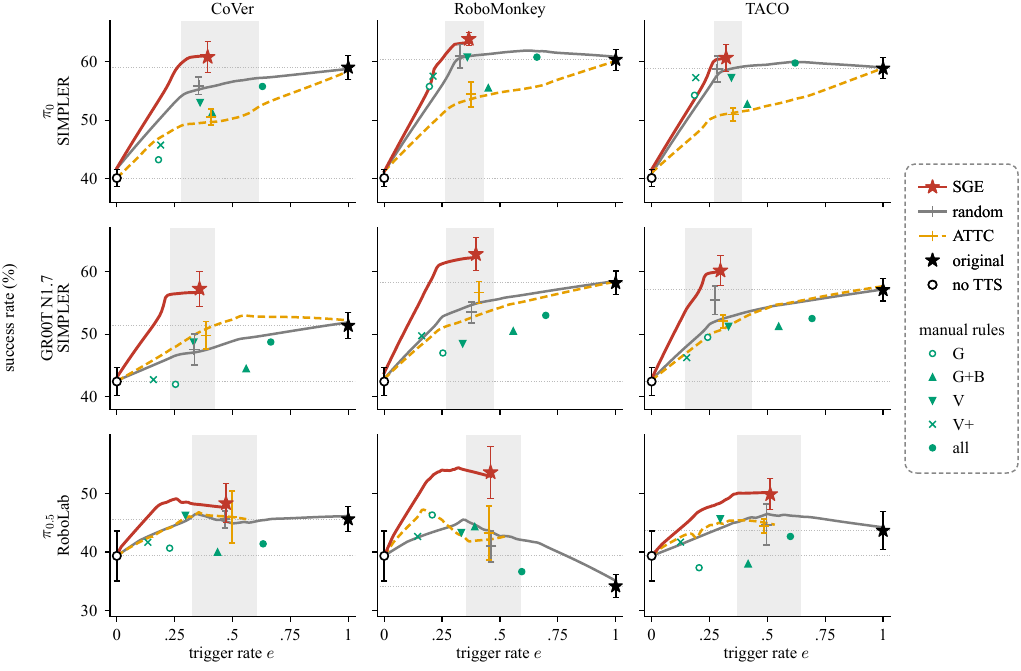}
\caption{\textbf{Trade off between success rate and compute.} Rows: policies and benchmarks; columns: TTS strategies. The horizontal axis is the
trigger rate $e$, the fraction of decision steps at which the selector runs. 
The red star marks the SGE at $\theta=0$. 
The grey and orange crosses mark random skipping and the ATTC-style
trigger run at the same trigger rate as the SGE. 
The black star marks the original TTS strategy and the hollow circle no TTS.
Error bars show $\pm$ one SD where the setting was replicated. Dotted lines
mark the full-TTS and no-TTS levels, the shaded band spans the per-task trigger rates of the SGE at $\theta=0$, and
the SGE curve ends at $\theta=0$ which is the default setting for SGE. The manual rules G, G+B, V, V+ and all are defined in \cref{sec:setup}.}
\label{fig:frontier}
\end{figure*}

\subsection{Experimental Setup}
\label{sec:setup}

\paragraph{Policies and simulation benchmarks.}
We apply our method to multiple policies and benchmarks to evaluate its generality. Our experiments use $\pi_0$ \cite{black2024pi_0}, fine-tuned on BridgeData~V2 \cite{walke2023bridgedata} by
INT-ACT \cite{fang2025intention} and GR00T N1.7 \cite{bjorck2025gr00t}, on the four WidowX tasks of SIMPLER \cite{li2024evaluating}. 
We use $\pi_{0.5}$ \cite{intelligence2025pi_} on ten tasks of RoboLab \cite{yang2026robolab}, an Isaac Lab
benchmark on the DROID platform \cite{khazatsky2024droid}. 

\paragraph{TTS strategies and setting.}
We evaluate our SGE performance across multiple TTS strategies. We use three published strategies: 
CoVer \cite{kwok2026scaling}, which selects among the sampled action candidates with a contrastive verifier; RoboMonkey \cite{kwok2025robomonkey}, which ranks them with a learned reward model; and TACO \cite{yang2025steering}, which picks the candidate with the highest pseudo-count of familiarity. On SIMPLER a step applies TTS generates $N=40$ candidate chunks in one batched forward pass. On RoboLab, $N=100$ candidates are sampled per step.

\paragraph{Baselines.}
We compare with the following baselines. \emph{(1) Original TTS strategy} scales every step, while \emph{(2) no TTS} none.
\emph{(3) Random skipping} scales each step randomly and independently with probability $e$.
\emph{(4) ATTC-style} is the uncertainty trigger of VLA-ATTC \cite{li2026vla} re-implemented on our candidate generator: it draws two chunks at every step and scales when their disagreement exceeds a threshold that sets the
budget (\cref{sec:supp_attc}). 
\emph{(5) Manual rules} are five fixed schedules that need no training: 
\emph{G} scales a step after a change of the gripper command; \emph{G+B}
scales that step and the two after it (B); \emph{V} and \emph{V+} scale a step when the arm's displacement exceeds
$1\times$ and $1.5\times$ the episode's mean so far; and \emph{all} scales a step at which G or V+ is triggered and the
two that follow.

\paragraph{SGE training data and evaluation.}
Each TTS strategy has its own training corpus and its own SGE, because the action chunk executed at a step will be different according to different strategies, which leads to difference effect of TTS even at the same step.
We collect $15{,}000$ rollouts per strategy on SIMPLER, every training scene run at nine trigger rates
$e\in\{0.1,\dots,0.9\}$, on layouts disjoint from the evaluation layouts and without any demonstration ($66$--$103$ GPU-hours). %
On RoboLab each strategy uses $5{,}400$ rollouts. 
We set $\lambda = 1$ for ridge regression. 
For evaluation, on SIMPLER every test is run as $10$ replicates of $100$ episodes
per task; we report success rates $\pm$ one between-replicate SD. 
RoboLab tests are runs of $10$ episodes per task, five replicates for each run of the SGE and its same-budget baselines.

\paragraph{Evaluation metrics.}
We focus on both the policy's performance and efficiency. In terms of performance, we report the average success rate of each task. For efficiency, we report average inference frequency and total inference time per successful episode.

\paragraph{Real-world evaluation.}
We deploy real-world evaluation on an AgileX PiPER 6-DoF arm. 
We collect 300 human demonstrations (3 task different from evaluation, 100 demonstrations per task) to fine-tune the $\pi_{0.5}$ policy \cite{intelligence2025pi_} with LoRA and train the TACO selector. 
The policy generates $100$ candidates for TTS steps. 
We train SGE on $180$ randomized episodes, which contains $9$ trigger rate $e\in\{0.1,\dots,0.9\}$ for each of the $20$ initial %
layouts that is not in the test set.
We test on two tasks: put the banana on the tape, and put the onion on the cube.
For each task, we runs $50$ episodes on the same five test placements ($10$ each) for both SGE and other baseline schedules.

\subsection{Simulation Evaluation Results}
\label{sec:sim}

\begin{table}[t]\centering\footnotesize
\caption{\textbf{Same budget, better performance.} Success rate (\%) $\pm$ SD over replicates.
Random skipping and the ATTC-style strategy runs at the trigger rate of the SGE, so the three share the same compute budget. 
}
\label{tab:main}
\setlength{\tabcolsep}{2.6pt}
\newcommand{\pmt}{{\pm}} 
\begin{tabular}{@{}l c rrr>{\columncolor{blue!7}}r@{}}
\toprule
TTS strategy & no TTS & \multicolumn{1}{c}{original} & \multicolumn{1}{c}{random} & \multicolumn{1}{c}{ATTC} &
\multicolumn{1}{>{\columncolor{blue!7}}c@{}}{\textbf{SGE} (ours)} \\
\midrule
\multicolumn{6}{@{}l}{\emph{$\pi_0$ on SIMPLER}}\\
CoVer & \multirow{3}{*}{$40.1\pmt1.5$} & $59.0\pmt2.1$ & $55.9\pmt1.5$ & $50.5\pmt1.3$ & $\mathbf{60.8\pmt2.6}$ \\
RoboMonkey & & $60.3\pmt1.8$ & $60.9\pmt2.0$ & $54.4\pmt2.2$ & $\mathbf{63.9\pmt1.2}$ \\
TACO & & $58.8\pmt1.8$ & $58.8\pmt2.2$ & $51.0\pmt1.1$ & $\mathbf{60.7\pmt2.3}$ \\
\midrule
\multicolumn{6}{@{}l}{\emph{GR00T N1.7 on SIMPLER}}\\
CoVer & \multirow{3}{*}{$42.5\pmt2.2$} & $51.4\pmt2.1$ & $47.5\pmt2.5$ & $49.8\pmt2.2$ & $\mathbf{57.2\pmt2.8}$ \\
RoboMonkey & & $58.2\pmt1.9$ & $53.5\pmt1.7$ & $56.6\pmt1.8$ & $\mathbf{62.8\pmt2.7}$ \\
TACO & & $57.1\pmt1.8$ & $55.4\pmt2.3$ & $52.0\pmt1.0$ & $\mathbf{60.1\pmt2.4}$ \\
\midrule
\multicolumn{6}{@{}l}{\emph{$\pi_{0.5}$ on RoboLab}}\\
CoVer & \multirow{3}{*}{$39.4\pmt4.3$} & $45.6\pmt2.2$ & $45.6\pmt1.4$ & $46.0\pmt4.4$ & $\mathbf{48.3\pmt3.3}$ \\
RoboMonkey & & $34.2\pmt1.9$ & $41.0\pmt2.6$ & $43.3\pmt4.6$ & $\mathbf{53.6\pmt4.4}$ \\
TACO & & $43.7\pmt3.2$ & $44.7\pmt3.5$ & $44.4\pmt1.2$ & $\mathbf{49.9\pmt2.6}$ \\
\bottomrule
\end{tabular}
\end{table}

\paragraph{Trade off between success rate and compute.}
We apply multiple thresholds for our method and baselines to evaluate the trade-off between success rate and compute (i.e., different TTS trigger rates), which is shown in \cref{fig:frontier}. 
The SGE success rate improves fastest under higher trigger rate:
SGE's curve reaches the success rate of the original TTS strategy (dotted) at roughly a third of the budget under all the settings and then exceeds it, and it lies above random skipping, as well as ATTC-style trigger across all the budget range. 
The ATTC-style trigger lies below random skipping for most of the scenarios. Thus, we can conclude that spending compute where the policy is unsure is not the right schedule, which even worse than spending it at random. 
We also find out that apply TTS every step is not the best use of the compute.
With RoboMonkey the random-skipping curve peaks before $e=1$, and on RoboLab, where $\pi_{0.5}$ draws $100$ candidates per scaled step,
original TTS strategy adds only a few points with CoVer and TACO and lowers the success rate with RoboMonkey, decrease the success rate from $39.4\%$ to $34.2\%$.

\paragraph{Same budget, better performance.}
\Cref{tab:main} zooms in on the runs for our SGE's default setting (i.e., $\theta=0$). 
With smaller compute budget compared to original strategy, which applies TTS on all the steps, our SGE also performs better in success rate for all nine settings. 
This evidence again support our claim that applying TTS at every step is not necessary, and scaling some steps can even make the policy perform worse.
With the same compute budget, our SGE beats the random skipping and ATTC-style TTS strategies in success rate for all nine settings. 
This shows us that the TTS strategy should be learned by our SGE, but not by randomly choose or by manually selecting.

\paragraph{Average inference frequency and time.}
We profile inference time, including candidate generation, selector, and SGE, without the simulator on one NVIDIA B200 (\cref{tab:latency}). 
At its $\theta=0$ default setting, the SGE raises the average inference frequency of the original TTS strategy in all nine settings, by $1.2$--$2.0\times$, and cuts the inference time per successful episode by $16$--$49\%$, while also raising the success rate (\cref{tab:main}). 
The gain grows with what a scaled step costs relative to a skipped one. 
It is largest with RoboMonkey, whose $7$B reward model dominates the
step, and on RoboLab, where each scaled step draws $100$ candidates. 
The decision itself costs one dot product, $10^{-5}$\,s.
On $\pi_0$ with CoVer, our SGE increases the average inference frequency to $4.76$ Hz. 
Therefore, applying SGE can improve the inference frequency of the existed TTS strategies and make the control frequency acceptable for TTS.

\begin{table}[t]\centering\footnotesize
\caption{\textbf{Average inference frequency and inference time} (one NVIDIA B200 GPU, $12$ CPU cores). Average
frequency: decisions per second on average; 
s / episode: inference seconds per
successful episode. Gain and saved: the SGE against original TTS strategy.}
\label{tab:latency}
\setlength{\tabcolsep}{5.5pt}
\begin{tabular}{@{}l r>{\columncolor{blue!7}}rr r>{\columncolor{blue!7}}rr@{}}
\toprule
 & \multicolumn{3}{c}{average frequency (Hz) $\uparrow$} & \multicolumn{3}{c}{s / episode $\downarrow$} \\
\cmidrule(lr){2-4}\cmidrule(l){5-7}
TTS Strategy & \multicolumn{1}{c}{original} & \multicolumn{1}{>{\columncolor{blue!7}}c}{SGE} & \multicolumn{1}{c}{gain} &
\multicolumn{1}{c}{original} & \multicolumn{1}{>{\columncolor{blue!7}}c}{SGE} & \multicolumn{1}{c@{}}{saved} \\
\midrule
\multicolumn{7}{@{}l}{\emph{$\pi_0$ on SIMPLER}}\\
CoVer & $3.55$ & $\mathbf{4.76}$ & $1.3\times$ & $4.1$ & $\mathbf{3.0}$ & $27\%$ \\
RoboMonkey & $1.97$ & $\mathbf{3.41}$ & $1.7\times$ & $6.5$ & $\mathbf{3.9}$ & $40\%$ \\
TACO & $3.89$ & $\mathbf{4.89}$ & $1.3\times$ & $3.4$ & $\mathbf{2.7}$ & $19\%$ \\
\midrule
\multicolumn{7}{@{}l}{\emph{GR00T N1.7 on SIMPLER}}\\
CoVer & $2.86$ & $\mathbf{3.78}$ & $1.3\times$ & $4.4$ & $\mathbf{3.4}$ & $23\%$ \\
RoboMonkey & $1.77$ & $\mathbf{2.82}$ & $1.6\times$ & $7.2$ & $\mathbf{4.4}$ & $39\%$ \\
TACO & $3.16$ & $\mathbf{3.94}$ & $1.2\times$ & $4.1$ & $\mathbf{3.4}$ & $16\%$ \\
\midrule
\multicolumn{7}{@{}l}{\emph{$\pi_{0.5}$ on RoboLab}}\\
CoVer & $1.37$ & $\mathbf{2.57}$ & $1.9\times$ & $23.9$ & $\mathbf{12.5}$ & $48\%$ \\
RoboMonkey & $0.83$ & $\mathbf{1.69}$ & $2.0\times$ & $39.0$ & $\mathbf{21.2}$ & $46\%$ \\
TACO & $1.48$ & $\mathbf{2.63}$ & $1.8\times$ & $21.3$ & $\mathbf{10.9}$ & $49\%$ \\
\bottomrule
\end{tabular}
\end{table}

\subsection{Real-World Evaluation Results}
\label{sec:robot}

\begin{figure}[t]\centering
\includegraphics[width=\linewidth]{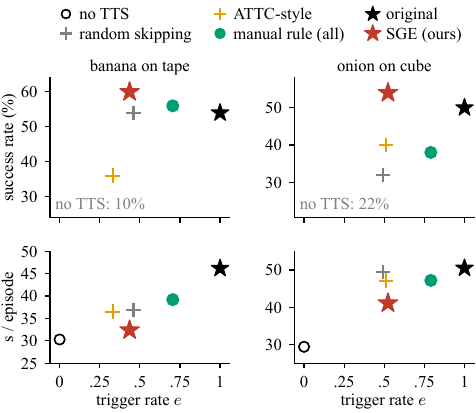}
\caption{\textbf{Real-world evaluation: success rate and completion time against compute}. Top: success rate. Bottom: wall-clock seconds per episode. The manual rule is the
``all'' rule of \cref{sec:setup}.}
\label{fig:robot}
\end{figure}

On an AgileX PiPER arm, we run two tasks the policy was never trained on,
$50$ episodes each on the same five layouts (\cref{fig:robot}). 
On \emph{banana on tape} every TTS schedule makes the VLA perform better, and the SGE performs the best with success rate of $60\%$. In the meantime, SGE has fewer selector calls than random skipping, the manual rule and the original strategy, as well as the shortest completion time of any TTS schedule. 
On \emph{onion on cube} the SGE reaches the success rate of $54\%$, against $50\%$ for original TTS strategy at twice the calls, $38\%$ for the
manual rule and $32\%$ for random skipping at the same budget. 
Its episodes are $19\%$ shorter than
original's and $17\%$ shorter than random skipping's.
In conclusion, SGE also performs better and faster on real-world evaluation.

\begin{figure}[t]\centering
\includegraphics[width=\linewidth]{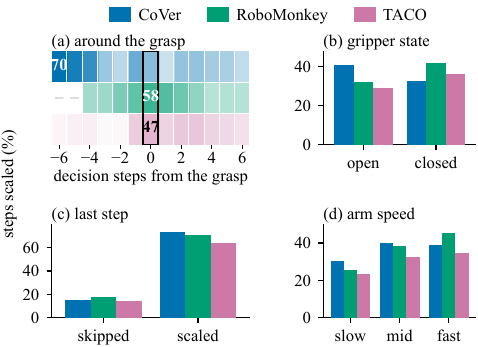}
\caption{\textbf{When the SGE spends compute} 
($\pi_0$ on SIMPLER). (a) TTS steps around the step at which the gripper first closes (framed),
one row per selector, 
each row's maximum printed.
(b) TTS steps with the gripper open or closed; (c) after a skipped or a TTS step; (d) by the arm's speed before the decision.}
\label{fig:learned}
\end{figure}

\begin{figure*}[t]\centering
\includegraphics[width=\textwidth]{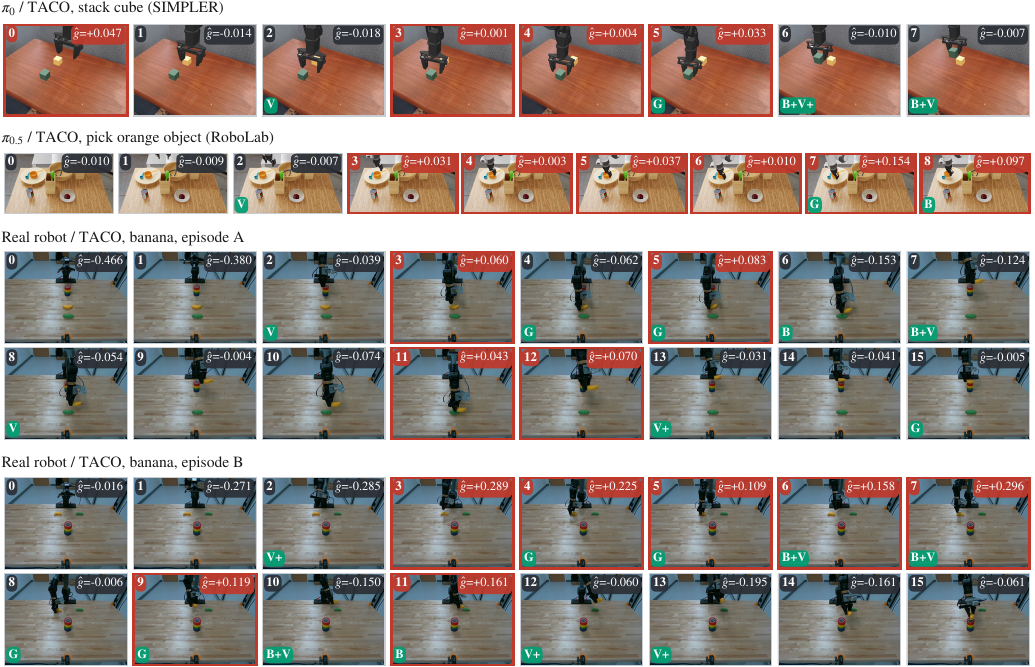}
\caption{\textbf{Illustration of SGE prediction in episodes.} Successful episodes at $\theta=0$ on SIMPLER,
RoboLab and a real robot, one frame per decision step. A red border marks the TTS steps triggered by SGE, the number in each frame is SGE's predicted gain $\hat g$. 
And a teal tag names the manual rule (\cref{sec:setup}) that triggers there.}
\label{fig:episodes}
\end{figure*}
\subsection{What the SGE Learned}
\label{sec:learned}

We investigate what kind of steps does the SGE prefer to scale. \Cref{fig:learned} 
analyzes the scaling preferences learned by SGE for $\pi_0$ at $\theta=0$, comparing the frequency of scaling decisions across different behavioral and robot-state patterns.
\Cref{fig:episodes} shows four episodes step by step, two of them on a real robot. First, TTS trigger rate peaks at the grasp state change. The RoboMonkey and TACO trigger TTS most often around the step
at which the gripper closes. The CoVer
triggers most at the start of the approach and around the grasp change (\cref{fig:learned}a, \cref{fig:learned}b). 
Second, TTS comes in bursts. 
A scaled step is followed by another scaled step $64$--$73\%$ of the time, a skipped step by a scaled one only $14$--$17\%$
of the time (\cref{fig:learned}c), so the gate commits to a phase of the motion rather than to isolated steps. 
Third, steps that follow a slow movement of the arm are triggered less, with $23$--$30\%$ trigger rate for the slowest against
$35$--$45\%$ for the fastest (\cref{fig:learned}d).
Notably, these patterns reflect only the statistical preferences of SGE rather than explicit decision rules. During execution, SGE makes scaling decisions based on the current observation and task instruction, allowing it to adapt to individual states rather than relying on manually designed heuristics, which may lead to suboptimal performance.
We show the ablation study on manual rules in \cref{sec:ablations}.

\section{Ablations}
\label{sec:ablations}

\paragraph{Manual rules can not replace the SGE.}
The learned SGE favors the grasp and fast motion to scale in runs (\cref{sec:learned}).  
We wrote these patterns as five fixed rules, which need no SGE and run at their own trigger rates: \emph{G} scales a step after a change of the gripper command; \emph{G+B}
scales that step and the two after it (B); \emph{V} and \emph{V+} scale a step when the arm's displacement exceeds
$1\times$ and $1.5\times$ the episode's mean so far; and \emph{all} scales a step at which G or V+ is triggered and the
two that follow.
\Cref{tab:rules} lists the exact drops in success rate, zooming in on the trade-off results of \cref{fig:frontier}.
Every rule falls below our SGE in all nine settings, by $9.1$ points of success rate on average.
Using all the manual rules together still performs worse than the SGE while scaling $1.2$--$2.3$ times as many steps.
The four episodes from our experiments in \cref{fig:episodes} also illustrate the necessity of the SGE: only part of the steps it scales match the manual rules.
We therefore conclude that manual rules cannot replace the SGE: the TTS strategy should be learned, not designed manually.

\begin{table}[t]\centering\footnotesize
\caption{\textbf{Manual rules against the SGE.} Each rule's success rate at its own trigger rate minus the
SGE's at $\theta=0$, in points. 
The manual rules G, G+B, V, V+ and all are defined in \cref{sec:setup}.
}
\label{tab:rules}
\setlength{\tabcolsep}{7pt}
\begin{tabular}{@{}l rrrrr@{}}
\toprule
 & \multicolumn{5}{c}{Success rate compared to SGE (\%)} \\
\cmidrule(lr){2-6}
TTS Strategy & G & G+B & V & V+ & all \\
\midrule
\multicolumn{6}{@{}l}{\emph{$\pi_0$ on SIMPLER}}\\
CoVer & $-17.5$ & $-9.5$ & $-7.8$ & $-15.0$ & $-5.0$ \\
RoboMonkey & $-8.1$ & $-8.4$ & $-3.1$ & $-6.4$ & $-3.1$ \\
TACO & $-6.4$ & $-7.9$ & $-3.4$ & $-3.4$ & $-0.9$ \\
\midrule
\multicolumn{6}{@{}l}{\emph{GR00T N1.7 on SIMPLER}}\\
CoVer & $-15.3$ & $-12.8$ & $-8.5$ & $-14.5$ & $-8.5$ \\
RoboMonkey & $-15.8$ & $-12.3$ & $-14.3$ & $-13.0$ & $-9.8$ \\
TACO & $-10.7$ & $-8.9$ & $-8.9$ & $-13.9$ & $-7.7$ \\
\midrule
\multicolumn{6}{@{}l}{\emph{$\pi_{0.5}$ on RoboLab}}\\
CoVer & $-7.7$ & $-8.3$ & $-2.1$ & $-6.7$ & $-6.9$ \\
RoboMonkey & $-7.3$ & $-9.3$ & $-10.3$ & $-10.9$ & $-16.9$ \\
TACO & $-12.5$ & $-11.9$ & $-4.2$ & $-8.2$ & $-7.2$ \\
\bottomrule
\end{tabular}
\end{table}

\begin{table}[t]\centering\footnotesize
\caption{\textbf{The effectiveness of predicted gain} ($\pi_0$ on SIMPLER). Scaling only the steps with negative scaling gain predicted by the same SGE. $\Delta_{\rm rnd}$ / $\Delta_{\rm org}$: success rate minus random skipping at the same trigger rate / minus original TTS strategy, in points.}
\label{tab:rank}
\setlength{\tabcolsep}{3pt}
\begin{tabular}{@{}l rr rr rr@{}}
\toprule
 & \multicolumn{2}{c}{CoVer} & \multicolumn{2}{c}{RoboMonkey} & \multicolumn{2}{c}{TACO} \\
\cmidrule(lr){2-3}\cmidrule(lr){4-5}\cmidrule(lr){6-7}
steps scaled & $\Delta_{\rm rnd}$ & $\Delta_{\rm org}$ & $\Delta_{\rm rnd}$ & $\Delta_{\rm org}$ & $\Delta_{\rm rnd}$ & $\Delta_{\rm org}$ \\
\midrule
\rowcolor{blue!7}
$\hat g>0$ (ours) & $\mathbf{+4.9}$ & $\mathbf{+1.8}$ & $\mathbf{+3.0}$ & $\mathbf{+3.5}$ & $\mathbf{+1.9}$ & $\mathbf{+1.8}$ \\
$\hat g\le 0$ & $-5.4$ & $-17.3$ & $-13.3$ & $-14.6$ & $-11.8$ & $-15.2$ \\
\bottomrule
\end{tabular}
\end{table}

\begin{table}[t]\centering\footnotesize
\caption{\textbf{Ablation on SGE label components} ($\pi_0$ on SIMPLER). One part of the label changed and retrain SGE on the same corpus, deployed at $\theta=0$; $e$: trigger rate, SR: success rate (\%).}
\label{tab:design}
\setlength{\tabcolsep}{3pt}
\begin{tabular}{@{}l rr rr rr@{}}
\toprule
 & \multicolumn{2}{c}{CoVer} & \multicolumn{2}{c}{RoboMonkey} & \multicolumn{2}{c}{TACO} \\
\cmidrule(lr){2-3}\cmidrule(lr){4-5}\cmidrule(lr){6-7}
label and features & $e$ & SR & $e$ & SR & $e$ & SR \\
\midrule
\rowcolor{blue!7}
SGE (ours) & $.39$ & $\mathbf{60.8}$ & $.37$ & $\mathbf{63.9}$ & $.32$ & $\mathbf{60.7}$ \\
outcome only & $.47$ & $48.8$ & $.46$ & $48.8$ & $.49$ & $46.8$ \\
unweighted & $.42$ & $55.0$ & $.21$ & $54.5$ & $.29$ & $55.5$ \\
uncentred & $.35$ & $60.0$ & $.38$ & $61.0$ & $.35$ & $60.5$ \\
\bottomrule
\end{tabular}
\end{table}

\paragraph{Ablation on SGE label components.}
For $\pi_0$ \cite{black2024pi_0} on SIMPLER benchmark \cite{li2024evaluating}, 
\Cref{tab:design} removes one component at a time from the label $g_{i,t}=(y_{i,t}-\bar y_e)\,w_{i,t}$ of
\cref{eq:gain}, where $y_{i,t}$ is the observed outcome and
$w_{i,t}=a_{i,t}/e-(1-a_{i,t})/(1-e)$. The \emph{outcome-only} label $y_{i,t}-\bar y_e$ ignores the decision, so
it scales where failure is predicted rather than where scaling helps: it falls $12$--$15$ points in success rate below the SGE and
below random skipping. The \emph{unweighted} label $(y_{i,t}-\bar y_e)(2a_{i,t}-1)$ ignores how rare the decision
was and degrades $5$--$9$ points in success rate. The \emph{uncentred} label $y_{i,t}\,w_{i,t}$ ignores the comparison between episodes and also falls below the SGE.

\paragraph{The effectiveness of predicted gain.}
\Cref{tab:rank} evaluates the effectiveness of SGE scores in predicting scaling gains by applying TTS only to the
steps the SGE scores positive ($\hat g>0$, our default) or only to those it scores non-positive ($\hat g\le 0$),
for $\pi_0$ on the SIMPLER benchmark. Scaling the positive steps beats both random skipping at the same trigger
rate and the original TTS strategy with every strategy. Scaling the remaining steps instead falls $5.4$--$13.3$
points below random skipping and $14.6$--$17.3$ points below the original strategy. The SGE thus identifies the steps where TTS helps and those where it does not.

\begin{table}[t]\centering\footnotesize
\caption{\textbf{Ablation on different candidate numbers} ($\pi_0$ on SIMPLER). The SGE fit with $40$ candidates deployed with $N$
without refitting, at $\theta=0$: its trigger rate $e$, and its success rate minus random skipping at the same
budget with the same $N$ ($\Delta_{\rm rnd}$) and minus original TTS strategy with $N$ ($\Delta_{\rm org}$), in points.}
\label{tab:ncand}
\setlength{\tabcolsep}{3pt}
\begin{tabular}{@{}r rrr rrr rrr@{}}
\toprule
 & \multicolumn{3}{c}{CoVer} & \multicolumn{3}{c}{RoboMonkey} & \multicolumn{3}{c}{TACO} \\
\cmidrule(lr){2-4}\cmidrule(lr){5-7}\cmidrule(lr){8-10}
$N$ & $e$ & $\Delta_{\rm rnd}$ & $\Delta_{\rm org}$ & $e$ & $\Delta_{\rm rnd}$ & $\Delta_{\rm org}$ & $e$ & $\Delta_{\rm rnd}$ & $\Delta_{\rm org}$ \\
\midrule
$16$ & $.38$ & $+9.8$ & $+5.8$ & $.38$ & $+3.0$ & $+1.2$ & $.33$ & $+1.2$ & $+4.8$ \\
\rowcolor{blue!7}
$40$ & $.39$ & $+4.9$ & $+1.8$ & $.37$ & $+3.0$ & $+3.5$ & $.32$ & $+1.9$ & $+1.8$ \\
$64$ & $.38$ & $+6.8$ & $+7.8$ & $.35$ & $+6.0$ & $+2.2$ & $.34$ & $+3.5$ & $+6.0$ \\
$128$ & $.40$ & $+9.0$ & $+2.0$ & $.38$ & $+6.0$ & $+2.0$ & $.34$ & $+6.0$ & $+8.8$ \\
\bottomrule
\end{tabular}
\end{table}

\paragraph{Ablation on different candidate numbers.}
For $\pi_0$ on the SIMPLER benchmark, the SGE fit with $40$ candidates is capable of transferring to the same TTS strategy with a different number of candidates without refitting. 
Deployed with $16$, $40$, $64$ or $128$ candidates on the same SGE, it stays above random skipping and above the original TTS strategy at the same $N$ on every selector, as shown in \cref{tab:ncand}.

\section{Conclusion}
\label{sec:conclusion}

Applying test-time scaling at every step is costly and unnecessary: its effectiveness varies substantially across
the steps of an episode, and scaling certain steps even lowers the success rate. We presented the Scaling Gain
Estimator, a lightweight linear model on the frozen policy's representation that learns \emph{when} to scale by
predicting the gain of applying TTS at the current step, trained only from the binary success/failure feedback of
TTS rollouts, without expert demonstrations or state resets. Across three VLA policies, three published selectors,
two simulation benchmarks and a real-world evaluation, it consistently exceeds the success rate of original TTS strategy and of
the same-budget baselines with substantially less inference time per episode.

{
    \small
    \bibliographystyle{ieeenat_fullname}
    \bibliography{references}
}

\clearpage
\twocolumn[
\centering
\Large
\textbf{\papertitle}\\
\vspace{0.5em}Appendix \\
\vspace{1.0em}
]
\appendix
\setcounter{figure}{0}\renewcommand{\thefigure}{S\arabic{figure}}
\setcounter{table}{0}\renewcommand{\thetable}{S\arabic{table}}

\section{The ATTC-style Trigger}
\label{sec:supp_attc}
At every decision step the trigger draws two chunks $c^{(1)},c^{(2)}\in\mathbb R^{H\times D}$ from the same context
with different noise, neither of which is executed, and measures their disagreement by dynamic time warping
\cite{sakoe1978dynamic},
\begin{align}
\Gamma_{i,j}&=\lVert c^{(1)}_i-c^{(2)}_j\rVert_2+\min\{\Gamma_{i-1,j},\Gamma_{i,j-1},\Gamma_{i-1,j-1}\},\label{eq:dtw}\\
u_t&=\Gamma_{H,H},\qquad a_t=\mathbf{1}[u_t>\tau],\label{eq:attc}
\end{align}
with $\tau$ setting the budget ($\tau\to0$ is full TTS). $\Gamma_{i,j}$ is the minimal cumulative distance of an
alignment of the first $i$ steps of $c^{(1)}$ with the first $j$ steps of $c^{(2)}$, so two chunks of the same
shape that differ only in timing still count as close. This is the trigger rule of VLA-ATTC \cite{li2026vla}
implemented on our candidate generator; for the trade-off curves $\tau$ is swept per task. 

\section{Proof of Proposition 1}
\label{sec:supp_theory}

\begin{proof}
Since $a_{i,t} \in \{0,1\}$, the observed outcome is $y^{(1)}_{i,t}$ when
$a_{i,t} = 1$ and $y^{(0)}_{i,t}$ when $a_{i,t} = 0$, so the label of
Eq.~\eqref{eq:gain} can be written as
\begin{equation}\label{eq:label-split}
g_{i,t} = \frac{a_{i,t}}{e_i}\big( y^{(1)}_{i,t} - \bar{y}_{e_i} \big)
        - \frac{1 - a_{i,t}}{1 - e_i}\big( y^{(0)}_{i,t} - \bar{y}_{e_i} \big).
\end{equation}
By (i),
$\mathbb{E}\big[ a_{i,t} \mid h_{i,t},\, y^{(0)}_{i,t},\, y^{(1)}_{i,t},\, e_i \big] = e_i$,
and by (ii) $\bar{y}_{e_i}$ is a constant given $e_i$. Taking the
expectation of Eq.~\eqref{eq:label-split} given $h_{i,t}$, the potential
outcomes and $e_i$,
\begin{align}
&\mathbb{E}\big[ g_{i,t} \mid h_{i,t},\, y^{(0)}_{i,t},\, y^{(1)}_{i,t},\, e_i \big] \nonumber\\
&\qquad= \frac{e_i}{e_i}\big( y^{(1)}_{i,t} - \bar{y}_{e_i} \big)
        - \frac{1 - e_i}{1 - e_i}\big( y^{(0)}_{i,t} - \bar{y}_{e_i} \big) \nonumber\\
&\qquad= y^{(1)}_{i,t} - y^{(0)}_{i,t}, \label{eq:cond-exp}
\end{align}
and by the law of total expectation,
\[
\mathbb{E}[ g_{i,t} \mid h_{i,t} ]
 = \mathbb{E}\big[ y^{(1)}_{i,t} - y^{(0)}_{i,t} \mid h_{i,t} \big]
 = g^{\star}(h_{i,t}). \qedhere
\]
\end{proof}

\section{Demo Videos}
\label{sec:supp_video}
The demo videos on our \href{\projectpage}{project page} show example episodes of the SGE at $\theta=0$ in all of our evaluation settings:
SIMPLER, RoboLab and the real-world evaluation. Each episode is played from the rollout's own camera. Whenever the frame
turns red, the SGE has decided to trigger TTS at the step, and the TTS strategy selects among the sampled candidates
($40$ per TTS step on SIMPLER, $100$ on RoboLab and on the real-world evaluation); a grey frame means that a single
sampled action chunk is executed without TTS.

\end{document}